\documentclass[conference]{IEEEtran}
\IEEEoverridecommandlockouts

\usepackage{eso-pic}

\usepackage{pgfplots}
\pgfplotsset{compat=1.18}

\usetikzlibrary{calc}

\definecolor{cUnitree}{RGB}{0,114,178}
\definecolor{cCustom} {RGB}{0,158,115}
\definecolor{cSpot}   {RGB}{230,159,0}
\definecolor{cANYmal} {RGB}{86,180,233}
\definecolor{cOther}  {RGB}{153,153,153}

\newcommand{\donutslice}[5]{%
  \fill[#5, opacity=0.92]
    (#1:#3) arc[start angle=#1, end angle=#2, radius=#3]
    -- (#2:#4) arc[start angle=#2, end angle=#1, radius=#4]
    -- cycle;
}

\newcommand{\donutlabelR}[5]{%
  \pgfmathsetmacro{\cx}{cos(#1)}\pgfmathsetmacro{\cy}{sin(#1)}%
  \draw[gray!55, line width=0.45pt]
      ({#2*\cx},{#2*\cy}) -- ({(#2+0.25)*\cx},{(#2+0.25)*\cy})
      -- ({#3*\cx},{#3*\cy}) -- ({#3*\cx+0.22},{#3*\cy});
  \node[anchor=west, align=left, font=\scriptsize, text width=1.55cm]
      at ({#3*\cx+0.26},{#3*\cy}) {#4\\[0.5pt]\textbf{#5}};
}

\newcommand{\donutlabelL}[5]{%
  \pgfmathsetmacro{\cx}{cos(#1)}\pgfmathsetmacro{\cy}{sin(#1)}%
  \draw[gray!55, line width=0.45pt]
      ({#2*\cx},{#2*\cy}) -- ({(#2+0.25)*\cx},{(#2+0.25)*\cy})
      -- ({#3*\cx},{#3*\cy}) -- ({#3*\cx-0.22},{#3*\cy});
  \node[anchor=east, align=right, font=\scriptsize, text width=1.55cm]
      at ({#3*\cx-0.26},{#3*\cy}) {#4\\[0.5pt]\textbf{#5}};
}

\definecolor{cVal}{RGB}{0,158,115}
\definecolor{cOS}{RGB}{213,94,0}

\usepackage{cite}
\usepackage{amsmath,amssymb,amsfonts}
\usepackage{textcomp}
\usepackage{xcolor}
\usepackage{stfloats}
\usepackage{array}
\usepackage{verbatim}
\usepackage{url}
\usepackage{xurl}
\usepackage{booktabs}
\usepackage{tabularx}
\usepackage{microtype}
\usepackage{tikz}
\usetikzlibrary{shadows, positioning, arrows.meta, calc}
\usepackage{enumitem}
\usepackage[hidelinks]{hyperref}
\setlist[itemize]{noitemsep, topsep=0pt, leftmargin=*}

\def\BibTeX{{\rm B\kern-.05em{\sc i\kern-.025em b}\kern-.08em
    T\kern-.1667em\lower.7ex\hbox{E}\kern-.125emX}}
\begin{document}

\AddToShipoutPictureFG*{%
  \AtPageLowerLeft{%
    \raisebox{0.6cm}{\makebox[\paperwidth]{%
      \parbox[b]{0.86\paperwidth}{\centering\fontsize{7}{8}\selectfont
        This is the accepted version of the paper published in
        \textit{2026 IEEE 24th International Symposium on Intelligent Systems and Informatics (SISY)},
        DOI: \href{https://doi.org/10.1109/SISY71351.2026.11738471}{10.1109/SISY71351.2026.11738471}.\\[1pt]
        \copyright~2026 IEEE. Personal use of this material is permitted. Permission from IEEE must be
        obtained for all other uses, in any current or future media, including reprinting/republishing
        this material for advertising or promotional purposes, creating new collective works, for resale
        or redistribution to servers or lists, or reuse of any copyrighted component of this work in other works.}%
    }}}}

\setlength{\floatsep}{8pt plus 2pt minus 2pt}
\setlength{\textfloatsep}{8pt plus 2pt minus 2pt}
\setlength{\intextsep}{8pt plus 2pt minus 2pt}
\setlength{\dblfloatsep}{8pt plus 2pt minus 2pt}
\setlength{\dbltextfloatsep}{8pt plus 2pt minus 2pt}
\setlength{\abovecaptionskip}{4pt}
\setlength{\belowcaptionskip}{0pt}

\bstctlcite{IEEEexample:BSTcontrol}

\title{\LARGE \bf
A Scoping Review of State-of-the-Art Industrial Use Cases, Hardware Platforms, and Reproducibility of Quadruped Robots
\thanks{This research was supported by the Consolidator Researcher Grant of Obuda University (Grant ID: OKPPKPC004).}
\thanks{Project 2024-1.2.3-HU-RIZONT-00069 has been implemented with support provided by the Ministry of Culture and Innovation of Hungary from the National Research, Development, and Innovation Fund, financed under the 2024-1.2.3-HU-RIZONT funding scheme.}
\thanks{Project 2024-1.2.11-TÉT-IPARI-TR--2025-00031 has been implemented with support provided by the Ministry of Culture and Innovation of Hungary, with the cooperation of the National Research, Development and Innovation Office, financed from the National Research, Development and Innovation Fund.}
}

\author{
    Panna Zsoldos$^{1}$, Zsombor Zrubka$^{2}$, Péter Galambos$^{1}$
    \thanks{$^{1}$Antal Bejczy Center for Intelligent Robotics, Research and Innovation Center of Obuda University, Budapest, Hungary.
    {\tt\small \{panna.zsoldos, peter.galambos\}@irob.uni-obuda.hu}}
    \thanks{$^{2}$Research and Innovation Center of Obuda University, Budapest, Hungary.
    {\tt\small zrubka.zsombor@uni-obuda.hu}}
}

\maketitle

\begin{abstract}
Quadruped robots are rapidly transitioning from research prototypes to deployable autonomous platforms in complex industrial environments. However, their technological maturity and operational bottlenecks remain fragmented
across the literature. This paper presents a systematic scoping review, following the PRISMA-ScR guidelines, to evaluate 88 recent publications, screened and charted through an LLM-assisted pipeline under human
verification. The final search was conducted on 4 June 2026. Our synthesis maps the primary deployment domains (predominantly Energy \& Power, General Industrial, and Construction \& AEC, followed by Mining) and identifies
visual/thermal inspection and exploration as the dominant application tasks, followed by 3D mapping and safety monitoring. The hardware analysis reveals a heavy reliance on commercial platforms (e.g., Unitree, ANYmal, Spot). Through a cross-tabulation of real-world deployments, we demonstrate that within the included peer-reviewed literature, while the reported end-to-end validation is exceptionally high (81 of 88 studies, 92.0\%), the reproducibility of the applied research is severely hindered by a critical lack of open-source availability (3 of 88 studies, 3.4\%). This review provides a comprehensive baseline of the current industrial quadruped ecosystem and highlights necessary directions for future transparent developments.
\end{abstract}


\section{Introduction}

Quadruped robots have recently become relevant mobile platforms for industrial inspection and monitoring tasks because they combine terrain adaptability with the ability to carry task-specific sensing payloads. Compared with wheeled or tracked autonomous mobile robots, legged systems can traverse stairs, uneven floors, narrow passages, and cluttered areas that are common in brownfield industrial facilities. This mobility makes them suitable for environments where the infrastructure was not originally designed for robotic operation \cite{hutter_anymal_2017}.

Current industrial quadruped applications are typically built around a commercial or research-grade legged platform equipped with additional perception and inspection sensors. Examples include Boston Dynamics Spot, ANYbotics ANYmal, Unitree platforms, and Ghost Robotics systems \cite{bostondynamics_spot, anybotics_anymal, ghost_robotics, unitree_robotics}. Recent syntheses cover the mechanical design, gait, and control of such platforms \cite{azeez_novel_2025}, or address a single vertical such as construction automation \cite{kakhkharov_quadruped_2026}. What remains uncharted is a cross-sectoral map of hardware-grounded industrial
deployments in which reproducibility is treated as a first-class outcome, which is the gap this review addresses.

Despite the growing number of applications, the literature remains fragmented regarding the actual technological maturity of these systems. Furthermore, particularly in safety-critical field deployments, the reliance on proprietary commercial ecosystems raises significant concerns regarding the transparency and reproducibility of applied quadruped research. 

Therefore, the aim of this review is to systematically assess the current usage of quadruped robots in industrial environments, and to critically evaluate their reproducibility through the lens of open-source availability. To map this emerging field and identify both technological patterns and deployment challenges, this study addresses three specific research questions:

\begin{quote}
\textit{RQ1: What are the primary industrial sectors and specific application tasks (use cases) where quadruped robots are currently reported, tested, or deployed?}
\end{quote}
\begin{quote}
\textit{RQ2: What are the prevalent hardware platforms enabling these deployments?}
\end{quote}
\begin{quote}
\textit{RQ3: What is the current level of physical or real-world validation of these robotic systems, and what are the main limitations regarding their reproducibility and open-source availability?}
\end{quote}

\section{Research Methodology}
\label{sec:methodology}

This study conducts a systematic scoping review to map the current state of research on quadruped robots in industrial environments. The findings and the overall review process are reported in accordance with the PRISMA Extension for Scoping Reviews (PRISMA-ScR) guidelines \cite{tricco_prisma_2018}. The literature search was performed across the Scopus and IEEE Xplore databases, capturing publications from 2019 to the date of the search (4 June 2026), reflecting the period when commercial quadruped platforms became increasingly relevant for real-world applications.

\begin{figure}[!t] \centering 
\includegraphics[width=\columnwidth]{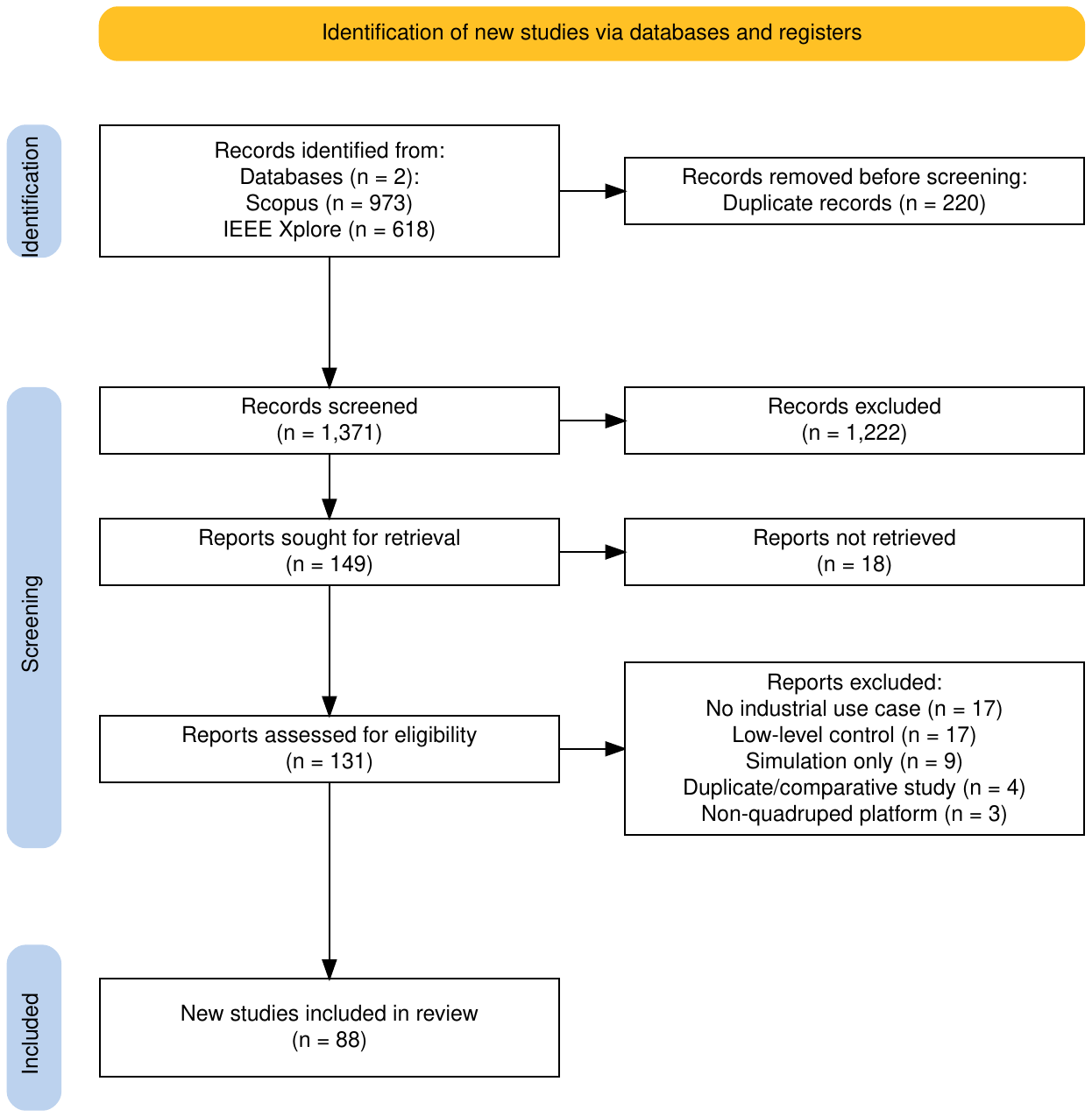} 
\caption{PRISMA-ScR flow diagram illustrating the study selection process. The following PRISMA Flow diagram generating tool was used to create this diagram: \url{https://estech.shinyapps.io/prisma_flowdiagram/} \cite{haddaway_prisma2020_2022}} 
\label{fig:prisma_scr} 
\end{figure}

To accelerate the screening and structured data extraction phases, an advanced large language model (gpt-oss:120b) was utilized as a decision-support tool. To ensure methodological rigor, the model’s outputs were systematically cross-checked by the primary reviewer: the initial abstract screening was verified via random sampling, while the full-text screening and data extraction were LLM-assisted but all final decisions and extracted variables were manually verified by the primary reviewer. The overall study selection workflow is summarized in Fig.~\ref{fig:prisma_scr}.

\subsection{Search Strategy: Databases and Syntax}
\label{subsec:search_strategy}

To comprehensively capture the current state of quadruped robot deployments in industrial settings, a systematic literature search was conducted across two major scientific databases: IEEE Xplore, serving as the central repository for robotics and automation research, and Scopus, chosen for its broad, multidisciplinary coverage of engineering and applied sciences.

The search syntax was constructed using Boolean logic to capture the intersection of two primary concepts: the robotic platform (Population) and the deployment environment (Context). The \textit{Concept} block was not included in the search string to maximize sensitivity; it was applied during screening. Within each conceptual group, relevant synonyms and alternative spellings were combined using the \texttt{OR} operator, while the wildcard asterisk (\texttt{*}) was utilized to account for truncation (e.g., robot, robots, robotic). To ensure high specificity, humanoid and bipedal platforms were explicitly excluded using the \texttt{NOT} operator.

The final search expression was formulated as follows. For the robotic platform, the query was: \textit{(``quadruped*'' OR ``four-legged'' OR ``legged robot*'' OR ``legged platform*'') AND NOT (``humanoid*'' OR ``bipedal'' OR ``two-legged'')}. 

To thoroughly cover the industrial context, a comprehensive set of keywords was applied to encompass various sectors and deployment environments. The query for the industrial domain was: \textit{(``industry'' OR ``industrial'' OR ``industry 4.0'' OR ``manufacturing'' OR ``factory'' OR ``factories'' OR ``warehouse*'' OR ``plant'' OR ``plants'' OR ``construction site*'' OR ``oil and gas'' OR ``mining'' OR ``power plant*'' OR ``harsh environment*'' OR ``production line*'' OR ``facilities'' OR ``logistics'' OR ``shop floor'' OR ``field deployment'')}. 

The intersection of these two blocks provided the primary dataset for the screening process.

\subsection{Inclusion and Exclusion Criteria}
\label{subsec:inclusion_exclusion}

The selection of primary studies was guided by the Population–Concept–Context (PCC) framework described by Peters et al.~\cite{peters_updated_2020}. To establish strict boundaries for eligibility, the core focus of this review was restricted to quadruped robots (\textit{Population}) performing autonomous or semi-autonomous tasks (\textit{Concept}) within real-world industrial environments (\textit{Context}). 

The detailed inclusion and exclusion criteria for each PCC element are systematically summarized in Table~\ref{tab:pcc_criteria}. These criteria were applied during two sequential screening stages: the initial title and abstract screening, followed by a comprehensive full-text assessment. Records meeting any of the exclusion criteria were immediately removed, and the entire selection procedure is transparently documented in the PRISMA-ScR flow diagram presented in Fig.~\ref{fig:prisma_scr}.

\begin{table*}[!t]
\centering
\caption{PCC-based eligibility criteria used in the scoping review}
\label{tab:pcc_criteria}
\footnotesize
\renewcommand{\arraystretch}{1.1}
\setlength{\tabcolsep}{5pt}
\begin{tabular}{p{1.1cm} p{8cm} p{7.9cm}}

\toprule
\textbf{PCC \newline element} & \textbf{Inclusion criteria} & \textbf{Exclusion criteria} \\
\midrule

\textbf{Population} 
&
Studies involving quadruped or four-legged robots capable of autonomous or semi-autonomous locomotion. This includes commercially available platforms, such as Boston Dynamics Spot, ANYbotics ANYmal, Unitree Go, etc., and research prototypes clearly identified as quadrupeds.
&
Studies focusing primarily on bipedal, humanoid, wheeled, tracked, or aerial platforms. Purely simulation-only studies were excluded unless the simulation was explicitly validated on physical quadruped hardware.
\\[2mm]

\textbf{Concept} 
&
Studies presenting a concrete industrial task, such as inspection, mapping, logistics, or safety monitoring, together with a description of the robot's hardware configuration.
&
Studies focusing solely on component-level topics, such as actuator design, gait optimization, joint mechanics, low-level control, or kinematics, without any demonstrated industrial use case. Purely theoretical works proposing algorithms or architectures without implementation on a quadruped platform were also excluded.
\\[2mm]

\textbf{Context} 
&
Studies reporting deployment or experimental validation in an industrial setting, including real-world plants, warehouses, construction sites, power plants, mines, oil-and-gas facilities, or other harsh industrial environments. High-fidelity industrial simulations were included if they faithfully reproduced real-world constraints, such as dust, vibration, dynamic obstacles, or complex operational layouts, and were accompanied by hardware-in-the-loop or hardware-based verification. English-language publications from 2019 onward were included.
&
Studies situated in non-industrial domains, including military, space exploration, agriculture, healthcare, disaster response, and search-and-rescue. Laboratory-only experiments that did not emulate industrial conditions, such as tests on indoor lab floors or empty corridors without realistic obstacles, were excluded. Non-English publications, conference or workshop abstracts without full papers, grey literature, technical reports, patents, theses, and review articles were also excluded.
\\

\bottomrule
\end{tabular}
\end{table*}

\subsection{Data Extraction}
\label{subsec:data_extraction}

Following the completion of the two-stage screening process, the final 88 included studies were subjected to structured data extraction. The purpose of this step was to transform the highly heterogeneous information reported in the selected publications into a standardized, comparable set of categories strictly aligned with the research questions. To handle the complexity of the papers and accelerate the process, the data extraction was performed with the assistance of an advanced large language model. To ensure strict methodological rigor and accuracy, the automated extraction was manually cross-checked and comprehensively verified by the primary reviewer for all included articles using a predefined charting structure. Complex cases and the interpretation of ambiguous categories were discussed with the supervisors to reach a consensus.

Because the exact Technology Readiness Level (TRL) \cite{mankins_technology_1995} of a custom robotic system is rarely reported explicitly and is difficult to infer reliably from scientific papers, this review did not assign precise numerical TRL scores to individual studies. Instead, technological maturity was operationalized as a binary indicator, specifically capturing whether the proposed system achieved real-world validation. Crucially, this binary was set at a deliberately higher bar than eligibility itself: a study could satisfy the inclusion criteria on the strength of its industrial use case and hardware-grounded methodology, yet still be classified as not validated. A study was marked as real-world validated only when the fully integrated quadruped system was demonstrated end-to-end in its actual target environment, that is, an operational industrial site. Conversely, studies whose strongest reported evidence remained at the simulation level, or covered only isolated subsystems (e.g., a perception model evaluated offline, or a planner validated solely in a simulator) without an integrated in-situ demonstration, were classified as not validated.

Extracted data was strictly aligned with the research questions: targeted \textit{industry sector and application task} (RQ1); explicitly utilized \textit{robot platform} (RQ2); and system maturity, measured by \textit{real-world validation and open-source availability} to assess reproducibility (RQ3).

\subsection{Study Selection}
\label{subsec:study_selection}

The initial literature search yielded a total of 1591 potentially relevant publications. Deduplication was performed using a custom Python script that identified matching records based on their titles and Digital Object Identifiers (DOIs), successfully removing 220 duplicates. The titles and abstracts of the remaining 1371 unique articles were then screened. To accelerate this phase, an advanced large language model (gpt-oss:120b) was utilized as a primary decision-support tool (categorizing records into ``Include'', ``Exclude'', and ``Maybe''). 

To validate the reliability of this automated approach, a random sample of 100 records, specifically targeting cases where the LLM made a definitive binary decision (``Include'' or ``Exclude''), was independently screened by the primary reviewer to establish human-LLM inter-rater reliability. The analysis yielded an absolute agreement of 76.0\% and a Cohen's $\kappa$ of 0.40, indicating moderate agreement. While the $\kappa$ value reflects a high rate of false positives (the LLM conservatively over-promoted 21 irrelevant articles), this behavior is methodologically highly desirable for scoping reviews. The model operated with a strictly sensitive, recall-oriented bias, successfully identifying 95.4\% of relevant literature in the sample. During this 100-record validation, only 3 false negatives were identified, where the LLM had overly penalized abstracts lacking explicit industrial keywords. To reduce the risk of similar false negatives, the primary reviewer conducted a rapid manual safety-scan of the titles in the entire LLM-excluded pool to recover any similarly misclassified papers. 

Subsequently, after removing 18 entries where the full-text of the paper was not available, the remaining 131 articles promoted to the full-text screening phase (including all ``Maybe'' flags) underwent a hybrid evaluation process. The full texts were analyzed by the LLM to generate inclusion suggestions, which were then systematically compared against a comprehensive manual assessment. During this phase, the human reviewer individually examined the AI's reasoning and overrode the model's decisions whenever necessary, ensuring strict adherence to the inclusion criteria and human oversight over the final dataset.

The final, consolidated dataset encompassing all extracted variables for the 88 included studies has been made publicly available on GitHub \cite{github} to support future bibliometric analyses and reproducibility.

\section{Results}
\label{sec:results}

Following the systematic selection and data analysis procedures, the final dataset comprising 88 eligible publications was evaluated. The overall synthesis of the extracted data reveals a rapidly maturing technological landscape. Recent deployments demonstrate the increasing integration of commercial quadruped platforms with advanced, custom-built perception pipelines to tackle complex, real-world industrial challenges. The detailed findings of this systematic mapping, structured according to the predefined research questions, are presented in the following subsections.

\subsection{RQ1: Industrial Use Cases and Task Categories}

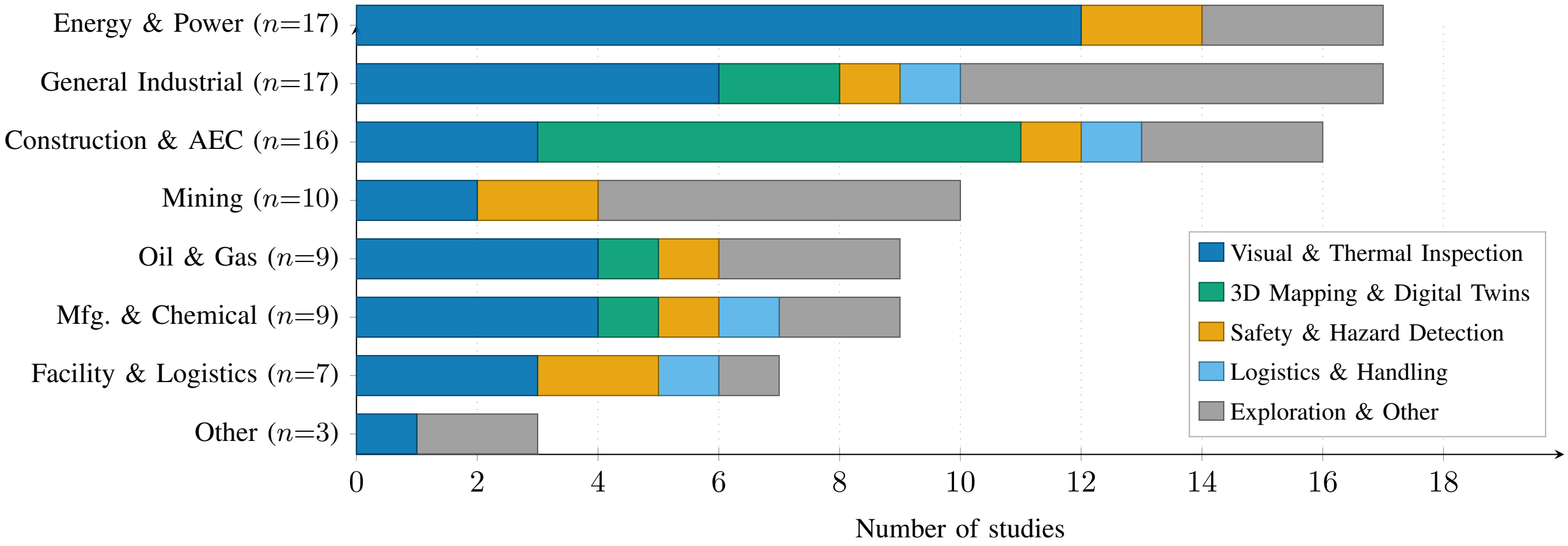
\begin{figure*}[t]
\centering
\definecolor{cUnitree}{RGB}{0,114,178}
\definecolor{cCustom} {RGB}{0,158,115}
\definecolor{cSpot}   {RGB}{230,159,0}
\definecolor{cANYmal} {RGB}{86,180,233}
\definecolor{cOther}  {RGB}{153,153,153}
\begin{tikzpicture}
\begin{axis}[
    xbar stacked,
    width          = 0.85\textwidth,
    height         = 6.5cm,
    bar width      = 13pt,
    enlarge y limits = {abs=0.52cm},
    xmin = 0,  xmax = 20,
    xtick          = {0,2,4,6,8,10,12,14,16,18},
    xlabel         = {Number of studies},
    xlabel style   = {font=\small, yshift=-2pt},
    ymin = -0.35,
    ytick          = data,
    yticklabels    = {
        Other ($n{=}3$),
        Facility \& Logistics ($n{=}7$),
        Mfg.\ \& Chemical ($n{=}9$),
        Oil \& Gas ($n{=}9$),
        Mining ($n{=}10$),
        Construction \& AEC ($n{=}16$),
        General Industrial ($n{=}17$),
        Energy \& Power ($n{=}17$)
    },
    yticklabel style = {font=\small, align=right},
    tick align     = outside,
    axis x line    = bottom,
    axis y line    = left,
    xmajorgrids    = true,
    grid style     = {dotted, gray!40},
    legend style   = {
        at             = {(0.985, 0.04)},
        anchor         = south east,
        font           = \footnotesize,
        legend columns = 1,
        row sep        = 2pt,
        cells          = {anchor=west},
        draw           = gray!60,
        fill           = white,
        fill opacity   = 0.92,
        text opacity   = 1,
    },
    every axis plot/.append style = {fill opacity=0.92, draw opacity=1},
    clip = false,
]
\addplot[xbar stacked,
    fill=cUnitree,
    draw=cUnitree!60!black,
] coordinates {(1,0)(3,1)(4,2)(4,3)(2,4)(3,5)(6,6)(12,7)};
\addplot[xbar stacked,
    fill=cCustom,
    draw=cCustom!60!black,
] coordinates {(0,0)(0,1)(1,2)(1,3)(0,4)(8,5)(2,6)(0,7)};
\addplot[xbar stacked,
    fill=cSpot,
    draw=cSpot!60!black,
] coordinates {(0,0)(2,1)(1,2)(1,3)(2,4)(1,5)(1,6)(2,7)};
\addplot[xbar stacked,
    fill=cANYmal,
    draw=cANYmal!60!black,
] coordinates {(0,0)(1,1)(1,2)(0,3)(0,4)(1,5)(1,6)(0,7)};
\addplot[xbar stacked,
    fill=cOther,
    draw=cOther!60!black,
] coordinates {(2,0)(1,1)(2,2)(3,3)(6,4)(3,5)(7,6)(3,7)};

\legend{Visual \& Thermal Inspection, 3D Mapping \& Digital Twins, Safety \& Hazard Detection, Logistics \& Handling, Exploration \& Other}
\end{axis}
\end{tikzpicture}
\caption{Distribution of application tasks ($n=88$) across the consolidated industrial sectors (RQ1). Bars are segmented by the five primary high-level use cases extracted from the literature.}
\label{fig:sectors_usecases}
\end{figure*}

To address the primary research question regarding the application of quadruped robots, the extracted data reveals that deployments converge around specific high-level goals uniquely tailored to the environmental constraints of different industrial sectors. The overall distribution of these specific application tasks across the eight consolidated domains is systematically mapped in Fig.~\ref{fig:sectors_usecases}.

The analysis identifies five primary categories of robotic use cases. The most prominent application is \textit{Visual \& Thermal Inspection} ($n=35$), which is most prominent in the Energy \& Power sector and is also the largest category within both the Manufacturing \& Chemical and Oil \& Gas sectors. In these scenarios, robots are tasked with autonomously reading analog and digital gauges, mapping the thermal signatures of high-temperature pipelines, and executing routine visual quality control. The second most frequent category is general \textit{Exploration \& Other} ($n=27$), concentrated most heavily in the Mining and General Industrial sectors, where the primary goal is to validate the robot's fundamental teleoperation and mobility limits in extreme, unstructured, and often subterranean environments before assigning task-specific payloads. Recurring instances include autonomous navigation and exploration in GPS-denied and subterranean settings, which alone accounts for six of the ten
Mining studies, SLAM-based state estimation and loop-closure evaluation in perceptually degraded scenes, and locomotion feasibility trials on non-standard surfaces such as high-temperature oily pipelines and vertical
structures. Due to the heterogeneous nature of these deployments, further subdivision of this category was not attempted.

The third category, \textit{3D Mapping \& Digital Twins} ($n=12$), is overwhelmingly concentrated in the Construction \& AEC domain. Quadrupeds equipped with high-fidelity LiDARs are deployed to navigate scaffolding, unpaved terrain, and completed indoor structures to generate high-resolution point clouds using advanced SLAM algorithms \cite{somlyai_improved_2024}, allowing for seamless integration with Building Information Modeling (BIM) workflows, which is consistent with the workflows reported in the construction management literature \cite{halder_construction_2023, yue_legged_2025}. Beyond routine mapping and inspection, quadrupeds are increasingly utilized for \textit{Safety \& Hazard Detection} ($n=10$), most frequently in the Energy \& Power, Mining, and Facility \& Logistics sectors. These specialized tasks include autonomous gas leak detection, radiation measurement in nuclear facilities, and the acoustic monitoring of anomalies. Finally, while still emerging, there is a growing trend of deploying legged robots for \textit{Logistics \& Handling} ($n=4$). These applications leverage the payload capacity of the quadrupeds for automated inventory monitoring, manipulation using mounted robotic arms, or the passive towing of materials across unstructured shop floors.

\subsection{RQ2: Prevalent Hardware Platforms}

\begin{figure}[t]
\centering
\begin{tikzpicture}[font=\small]
\def\Rin{1.10}
\def\Rout{2.10}
\def\Rtick{2.10}
\def\Rlab{2.55}
\def\gap{1.1}
\donutslice{90}{-8.18}{\Rin}{\Rout}{cUnitree}
\donutslice{-8.18+\gap}{-90.00}{\Rin}{\Rout}{cCustom}
\donutslice{-90.00+\gap}{-159.55}{\Rin}{\Rout}{cSpot}
\donutslice{-159.55+\gap}{-220.91}{\Rin}{\Rout}{cANYmal}
\donutslice{-220.91+\gap}{-270}{\Rin}{\Rout}{cOther}
\donutlabelR{40.91} {\Rtick}{\Rlab}{Unitree}{27.3\%}
\donutlabelR{-49.09}{\Rtick}{\Rlab}{Custom}{22.7\%}
\donutlabelL{-124.77}{\Rtick}{\Rlab}{Boston Dynamics Spot}{19.3\%}
\donutlabelL{-190.23} {\Rtick}{\Rlab}{ANYbotics ANYmal}{17.0\%}
\donutlabelL{-245.45}{\Rtick}{\Rlab}{Other / Unknown}{13.6\%}
\node[align=center] at (0,0)
    {\small $n$\,=\,\textbf{88}};
\end{tikzpicture}
\caption{Distribution of included studies by quadruped robot platform
($n=88$, RQ2). Percentages are rounded to one decimal place.}
\label{fig:platforms_donut}
\end{figure}
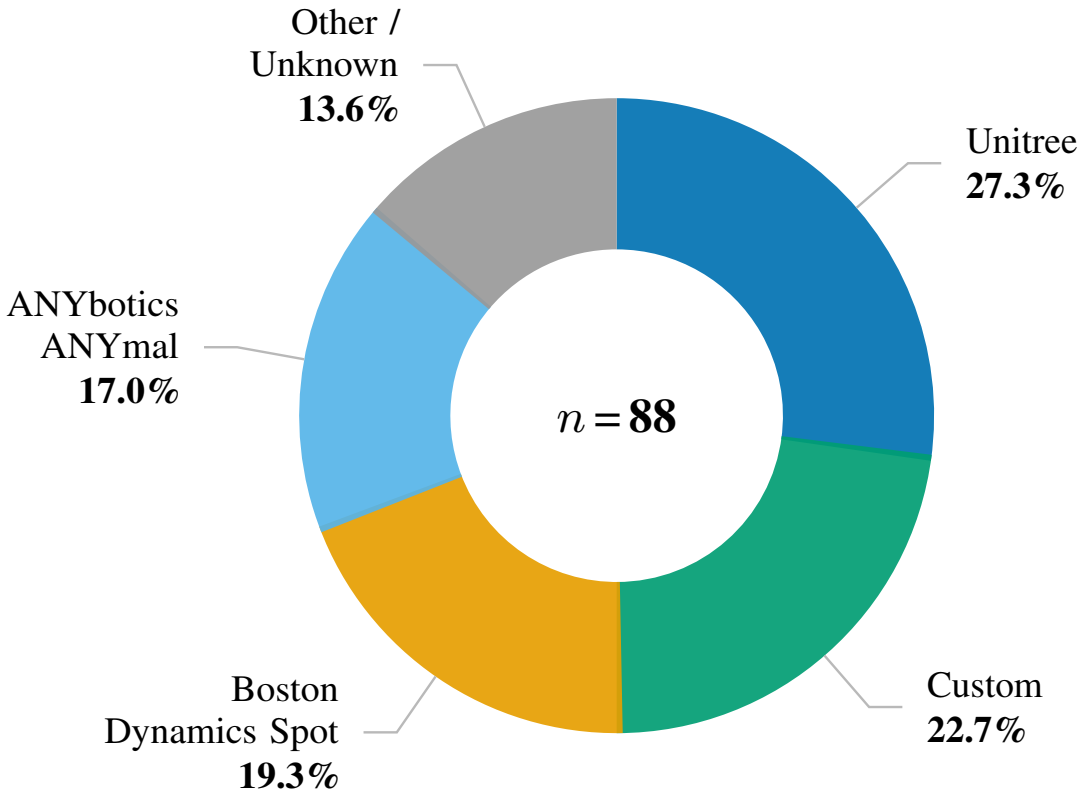

To establish the technological baseline enabling these industrial deployments, an evaluation of the utilized quadruped platforms reveals a diverse but highly concentrated hardware ecosystem, as visualized in Fig.~\ref{fig:platforms_donut}. Within the included literature, the most frequently reported platforms are from the Unitree series (27.3\%), which are highly favored for academic prototyping, algorithm development, and initial feasibility studies due to their cost-effectiveness and open developer interfaces. Custom-built and specialized research systems constitute the second largest group (22.7\%), allowing researchers to experiment with unique kinematic designs, novel actuation mechanisms, and highly specific payload integrations that commercial off-the-shelf robots cannot accommodate. 

In contrast, heavy-duty commercial platforms such as Boston Dynamics' Spot (19.3\%) and ANYbotics' ANYmal (17.0\%) are predominantly selected for robust, high-TRL (Technology Readiness Level) field deployments. These advanced systems are increasingly popular in sectors like Energy, Mining, and Oil \& Gas, where industrial certification, high payload capacity, and extreme environmental protection are critical requirements. The remaining portion of the literature utilizes various other niche platforms (e.g., Ghost Robotics) or does not explicitly specify the base hardware (13.6\%). 

Overall, this distribution highlights a clear dichotomy in the current hardware landscape: while high-end proprietary platforms are critical for actual heavy-industry integration and real-world execution, accessible and open research-grade quadrupeds remain the primary drivers for experimental validation and theoretical advancement.

\subsection{RQ3: Real-World Validation and Reproducibility}

To address the final research question regarding technological maturity, the extracted data indicates an exceptionally high level of real-world validation. Driven by the strict inclusion criteria of this review, the overwhelming majority of the analyzed papers successfully demonstrated their integrated systems in genuine industrial settings.

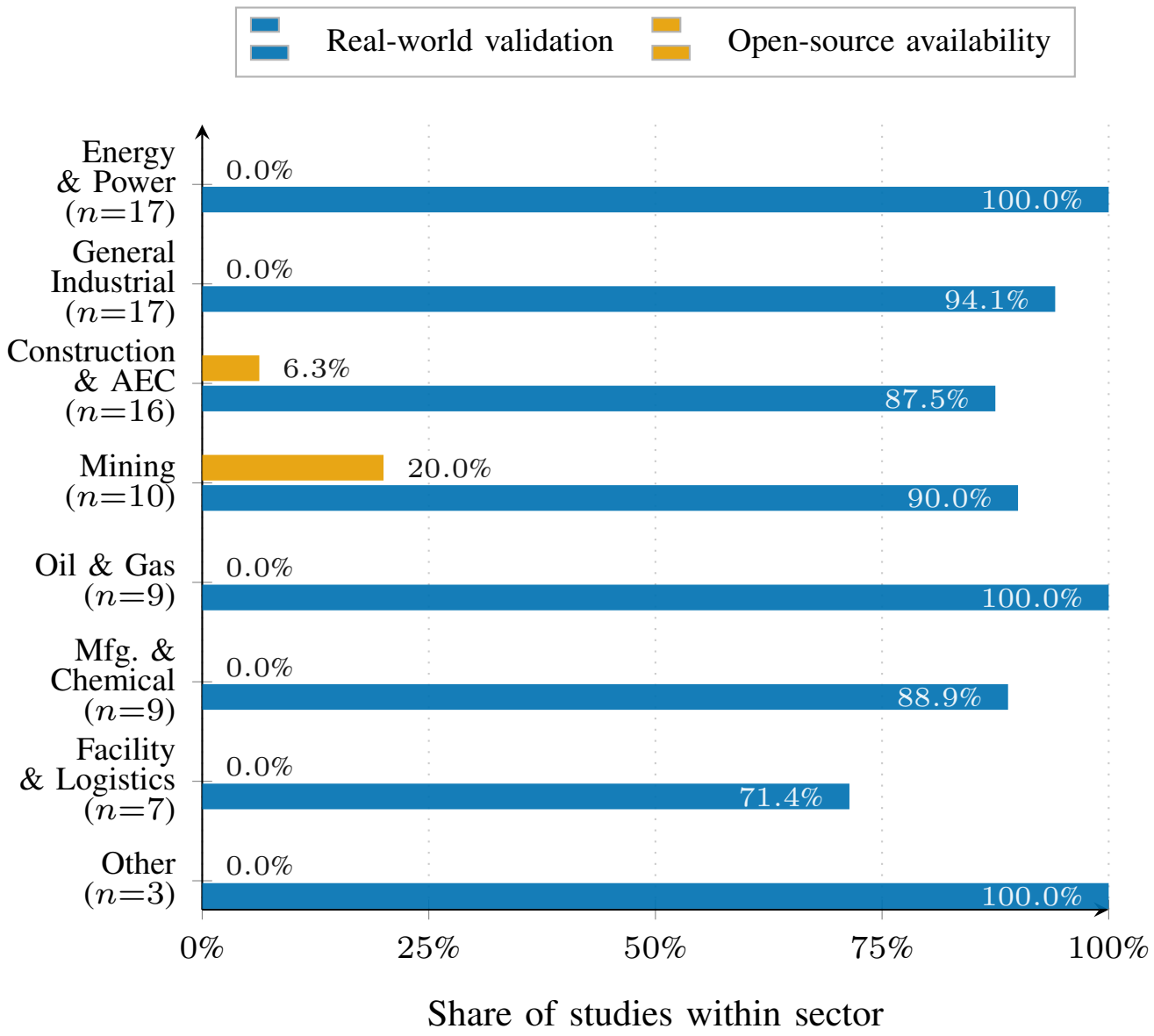
\begin{figure}[t]
\centering
\begin{tikzpicture}
\begin{axis}[
    xbar=1pt,
    width            = 0.95\columnwidth,
    height           = 7.5cm,
    bar width        = 5.5pt,
    enlarge y limits = false,
    ymin = -0.29, ymax = 7.6,
    clip = false,
    enlarge x limits = false,
    xmin = 0, xmax = 100,
    xtick            = {0,25,50,75,100},
    xticklabel       = {\pgfmathprintnumber{\tick}\%},
    xticklabel style = {font=\scriptsize},
    xlabel           = {Share of studies within sector},
    xlabel style     = {font=\footnotesize, yshift=-2pt},
    ytick            = data,
    yticklabels      = {
        Other\\($n{=}3$),
        Facility\\\& Logistics\\($n{=}7$),
        Mfg.\ \&\\Chemical\\($n{=}9$),
        Oil \& Gas\\($n{=}9$),
        Mining\\($n{=}10$),
        Construction\\\& AEC\\($n{=}16$),
        General\\Industrial\\($n{=}17$),
        Energy\\\& Power\\($n{=}17$)
    },
    yticklabel style = {align=right, font=\scriptsize\linespread{0.8}\selectfont},
    tick align       = outside,
    axis x line      = bottom,
    axis y line      = left,
    xmajorgrids      = true,
    grid style       = {dotted, gray!40},
    legend style     = {
        at             = {(0.5,1.06)},
        anchor         = south,
        legend columns = 2,
        font           = \scriptsize,
        draw           = gray!60,
        fill           = white,
        column sep     = 6pt,
    },
    every axis plot/.append style = {draw=none, fill opacity=0.92},
]
\addplot[fill=cUnitree,
    nodes near coords = {\pgfmathprintnumber[fixed, zerofill, precision=1]{\pgfplotspointmeta}\%},
    nodes near coords style = {font=\fontsize{6}{7}\selectfont, text=white, anchor=east, xshift=-2pt},
] coordinates
    {(100,0)(71.4,1)(88.9,2)(100,3)(90,4)(87.5,5)(94.1,6)(100,7)};
\addplot[fill=cSpot,
    nodes near coords = {\pgfmathprintnumber[fixed, zerofill, precision=1]{\pgfplotspointmeta}\%},
    nodes near coords style = {font=\fontsize{6}{7}\selectfont, anchor=west, xshift=1.5pt},
] coordinates
    {(0,0)(0,1)(0,2)(0,3)(20,4)(6.3,5)(0,6)(0,7)};
\legend{Real-world validation, Open-source availability}
\end{axis}
\end{tikzpicture}
\caption{Cross-tabulation of real-world validation and open-source availability across the eight consolidated industrial sectors ($N=88$). Consistently high physical maturity is contrasted with severely limited software transparency across all domains.}
\label{fig:rq3_sectors}
\end{figure}

However, a critical limitation and a significant source of systemic bias lie in the reproducibility of these scientific achievements. As illustrated by the cross-tabulation in Fig.~\ref{fig:rq3_sectors}, a dramatic contradiction exists between physical field verification and software transparency. In highly critical and commercialized sectors such as Energy \& Power and Oil \& Gas, the real-world validation rate stands at a perfect 100.0\%, yet open-source code availability in these domains is exactly 0.0\%. Across the entire database, open-source projects are critically rare, appearing exclusively in Mining (20.0\%) and Construction \& AEC (6.3\%).

This profound disparity stems directly from industrial stakeholder constraints. Because these robotic systems are validated on active production floors, pipelines, or nuclear facilities, the research is often bound by strict non-disclosure agreements, proprietary corporate data (e.g., architectural building information models), and closed software ecosystems. Consequently, while the physical readiness of industrial quadrupeds is rapidly advancing, researchers rarely make their custom codes publicly available. Open-source availability was coded as positive only when the study provided publicly accessible source code, software packages, or equivalent implementation artifacts. This lack of open-source sharing severely hinders the ability of the broader scientific community to objectively compare, verify, and build upon these state-of-the-art results. Furthermore, the inherent publication bias towards reporting only successful robot missions presents a risk of overestimating the current, everyday deployment readiness of these technologies.

Overall, 81 of 88 studies (92.0\%) reported real-world or high-fidelity physical validation, whereas only 3 of 88 studies (3.4\%) provided open-source code or comparable software artifacts.

\section{Threats to Validity}
\label{sec:threats}

While this scoping review was conducted following rigorous systematic methodologies, several potential threats to validity and limitations must be acknowledged. 

First, as this study was designed as a systematic scoping review, the literature search was strictly confined to peer-reviewed academic databases (Scopus and IEEE Xplore). Grey literature, patents, and non-peer-reviewed corporate white papers were consciously excluded. By doing so, we accepted the inherent risk of publication bias, meaning that unsuccessful industrial robot tests or proprietary corporate deployments that did not result in scientific publications were likely missed. However, due to the necessity of extracting reliable and verifiable primary technological data such as hardware configurations, maintaining an exclusive focus on peer-reviewed literature was the most methodologically justifiable decision to ensure data integrity.

By excluding papers mentioning humanoid robots, we might exclude relevant papers, even if humanoid robots are not part of the main system. This creates a limitation of excluding hybrid systems and more robot-agnostic solutions.

Second, there is a risk of researcher bias during the study selection and data extraction phases. Subjective interpretations of ambiguous terms, such as what constitutes a genuine industrial environment, could influence inclusion decisions. To mitigate this, the study established a strict Population-Concept-Context (PCC) framework. Furthermore, while the introduction of an LLM-based decision-support tool inherently carries the risk of algorithmic hallucination, this was explicitly addressed through a strict human-in-the-loop verification process. As detailed in the methodology (Section \ref{subsec:study_selection}), manual cross-checking identified and corrected ambiguous cases observed during validation and reduced the risk of false negatives, increasing the robustness of the final dataset. Although ambiguous cases were discussed with supervisors, no second independent reviewer screened the full dataset, creating a significant limitation. 

Thirdly, a significant threat to generalization arises from the platform concentration observed in the literature. A significant portion of the research relies on budget-friendly commercial platforms like Unitree (27.3\%) or custom-built solutions (22.7\%), while premium industrial platforms from Boston Dynamics (Spot) and ANYbotics (ANYmal) account for 36.3\% of the studies combined. This market and platform concentration makes it exceedingly difficult to determine whether alternative kinematic solutions might perform better in specific industrial niches, as they lack the standardized software stacks and widespread adoption of the leading platforms. To counteract over-interpretation, our review avoided assigning subjective 1--9 TRL scores to these systems, relying instead on a binary real-world validation metric to maintain objective reporting.

Two further constraints follow from the search itself. The query covered Scopus and IEEE Xplore only, so a small number of eligible studies indexed exclusively in Web of Science, the ACM Digital Library, or publisher-specific
repositories may have been missed. In addition, 18 of the 149 reports sought for retrieval (12.1\%) could not be obtained in full text and therefore could not be assessed against the eligibility criteria, which is a source of
attrition that our estimates cannot correct for.

\section{Discussion and Future Work}
The data reveals a stark hardware dichotomy: academia favors accessible, lower-cost, developer-friendly platforms such as Unitree for agile AI development, whereas safety-critical heavy-industry deployments in the literature tend to rely on premium, closed-source systems (e.g., Spot, ANYmal) where strict safety certifications and protection ratings may be required (e.g., IP ratings). The result is a technological ``valley of death'' and severe vendor lock-in for practitioners: state-of-the-art academic algorithms cannot easily transfer to proprietary industrial ecosystems, which hinders both reproducibility and vendor-agnostic automation.

Beyond the vendor-agnostic middleware and standardized inspection payload interfaces that would directly address this lock-in, three further directions follow from our data. First, benchmark datasets recorded on operational sites and released under aggregation schemes compatible with industrial non-disclosure constraints would decouple reproducibility from the disclosure of proprietary plant data. Second, legged mobile manipulation remains underexplored relative to its industrial potential (\textit{Logistics \& Handling}, $n=4$), with valve operation and sample collection as natural first targets. Third, the systematic reporting of aborted missions and observed failure modes would improve the community's ability to estimate genuine deployment readiness, which the current bias
towards successful missions obscures.

Our own next step is a feasibility study on the cost-effective Unitree GO2 Edu, implementing open-source computer vision algorithms for automated gauge reading and defect recognition under harsh industrial conditions, to test whether accessible platforms can carry transparent algorithmic payloads in genuine industrial environments.

Taken together, these findings indicate that the principal bottleneck in industrial quadruped research has shifted from physical deployment, which is now routinely demonstrated, to the transparency of the software that runs on
these platforms.

\section{Data Availability}

To ensure full transparency and reproducibility, and to address the exact challenges identified in RQ3 of this review, the complete extracted dataset (\textit{SISY2026\_ScopingIndustrialQuadruped.xlsx}), the Python scripts used
for deduplication and analysis, and the LLM prompt templates applied during screening and data extraction are openly available in the associated GitHub repository \cite{github}.

\bibliographystyle{IEEEtran}
\bibliography{sample}

\begin{thebibliography}{10}
\providecommand{\url}[1]{#1}
\csname url@samestyle\endcsname
\providecommand{\newblock}{\relax}
\providecommand{\bibinfo}[2]{#2}
\providecommand{\BIBentrySTDinterwordspacing}{\spaceskip=0pt\relax}
\providecommand{\BIBentryALTinterwordstretchfactor}{4}
\providecommand{\BIBentryALTinterwordspacing}{\spaceskip=\fontdimen2\font plus
\BIBentryALTinterwordstretchfactor\fontdimen3\font minus \fontdimen4\font\relax}
\providecommand{\BIBforeignlanguage}[2]{{%
\expandafter\ifx\csname l@#1\endcsname\relax
\typeout{** WARNING: IEEEtran.bst: No hyphenation pattern has been}%
\typeout{** loaded for the language `#1'. Using the pattern for}%
\typeout{** the default language instead.}%
\else
\language=\csname l@#1\endcsname
\fi
#2}}
\providecommand{\BIBdecl}{\relax}
\BIBdecl

\bibitem{hutter_anymal_2017}
M.~Hutter \emph{et~al.}, ``{ANYmal} -- a highly mobile and dynamic quadrupedal robot,'' \emph{Advanced Robotics}, vol.~31, no.~7, pp. 1--18, 2017.

\bibitem{bostondynamics_spot}
\BIBentryALTinterwordspacing
{Boston Dynamics}. (2026) {Spot}: The agile mobile robot. [Online]. Available: \url{https://bostondynamics.com/products/spot/}
\BIBentrySTDinterwordspacing

\bibitem{anybotics_anymal}
\BIBentryALTinterwordspacing
{ANYbotics}. (2026) {ANYmal}: Autonomous mobile robot for industrial inspection. [Online]. Available: \url{https://www.anybotics.com/robotics/anymal/}
\BIBentrySTDinterwordspacing

\bibitem{ghost_robotics}
\BIBentryALTinterwordspacing
{Ghost Robotics}. (2026) {Ghost Robotics}: Robots that feel the world. [Online]. Available: \url{https://www.ghostrobotics.io/}
\BIBentrySTDinterwordspacing

\bibitem{unitree_robotics}
\BIBentryALTinterwordspacing
{Unitree Robotics}. (2026) {Unitree Robotics}: Outstanding quadruped robots. [Online]. Available: \url{https://www.unitree.com/}
\BIBentrySTDinterwordspacing

\bibitem{azeez_novel_2025}
S.~Azeez, R.~K. Mandava, and N.~S. Naik, ``A novel review on quadruped robots design variants, gait modulation, and motion planning schemes,'' \emph{Journal of Field Robotics}, 2025.

\bibitem{kakhkharov_quadruped_2026}
A.~Kakhkharov, J.-W. Kim, and J.-h. Choi, ``Quadruped robots in construction automation: A comprehensive review of applications, localization, and site-level operations,'' \emph{Buildings}, vol.~16, no.~5, p. 962, 2026.

\bibitem{tricco_prisma_2018}
A.~C. Tricco \emph{et~al.}, ``{PRISMA} extension for scoping reviews ({PRISMA}-{ScR}): Checklist and explanation,'' \emph{Annals of Internal Medicine}, vol. 169, no.~7, pp. 467--473, 2018.

\bibitem{haddaway_prisma2020_2022}
N.~R. Haddaway, M.~J. Page, C.~C. Pritchard, and L.~A. McGuinness, ``{PRISMA}2020: An {R} package and {Shiny} app for producing {PRISMA} 2020-compliant flow diagrams,'' \emph{Campbell Systematic Reviews}, vol.~18, no.~2, p. e1230, 2022.

\bibitem{peters_updated_2020}
M.~D.~J. Peters \emph{et~al.}, ``Updated methodological guidance for the conduct of scoping reviews,'' \emph{JBI Evidence Synthesis}, vol.~18, no.~10, pp. 2119--2126, 2020.

\bibitem{mankins_technology_1995}
J.~C. Mankins, ``Technology readiness levels: A white paper,'' NASA, Office of Space Access and Technology, Advanced Concepts Office, Tech. Rep., 1995.

\bibitem{github}
\BIBentryALTinterwordspacing
{Antal Bejczy Center for Intelligent Robotics}. (2026) {ABC-iRobotics/ScopingIndustrialQuadrupedPaperDataset}. [Online]. Available: \url{https://github.com/ABC-iRobotics/ScopingIndustrialQuadrupedPaperDataset}
\BIBentrySTDinterwordspacing

\bibitem{somlyai_improved_2024}
L.~Somlyai and Z.~V{\'a}mossy, ``Improved {RGB-D} camera-based {SLAM} system for mobil robots,'' \emph{Acta Polytechnica Hungarica}, vol.~21, no.~8, pp. 107--124, 2024.

\bibitem{halder_construction_2023}
S.~Halder, K.~Afsari, E.~Chiou, R.~Patrick, and K.~A. Hamed, ``Construction inspection and monitoring with quadruped robots in future human-robot teaming: A preliminary study,'' \emph{Journal of Building Engineering}, vol.~65, p. 105814, 2023.

\bibitem{yue_legged_2025}
H.~Yue, Y.~Sun, N.~Zeng, S.~Chen, Y.~Tan, and Q.~Wang, ``Legged robots for construction management: Applications and challenges,'' \emph{Journal of Construction Engineering and Management}, vol. 151, no.~8, 2025.

\end{thebibliography}
\end{document}